%% file: main.tex
\documentclass[conference]{IEEEtran}
\usepackage{times}

\usepackage[numbers,sort]{natbib}
\usepackage{multicol}
\usepackage[bookmarks=true]{hyperref}

\usepackage{graphicx}
\usepackage{amsmath}
\usepackage{amsfonts}
\usepackage{xcolor}
\usepackage{colortbl}
\usepackage{cleveref}
\Crefname{figure}{Fig.}{Figs.}

\input{macros}

\begin{document}

\title{Design and Control of an Open-Source Biped under Intrinsic Structural Compliance}

\author{\IEEEauthorblockN{Elena Sorina Lupu\IEEEauthorrefmark{1},
Patrick Spieler\IEEEauthorrefmark{2},
Leo Zhang\IEEEauthorrefmark{3},
Adrian B. Ghansah\IEEEauthorrefmark{3},
Xichen Shi\IEEEauthorrefmark{4} and
Soon-Jo Chung\IEEEauthorrefmark{3}}
\IEEEauthorblockA{\IEEEauthorrefmark{1}Openmind Research Institute\quad
\IEEEauthorrefmark{2}Jet Propulsion Laboratory\quad
\IEEEauthorrefmark{3}California Institute of Technology\quad
\IEEEauthorrefmark{4}Independent Researcher}}

\IEEEoverridecommandlockouts
\IEEEaftertitletext{\vspace{-1\baselineskip}}
\maketitle

\begin{abstract}
\input{sections/00_abstract}
\end{abstract}

\IEEEpeerreviewmaketitle

\input{sections/01_introduction}
\input{sections/02_related_work}
\input{sections/05_hardware_design}
\input{sections/03_methods_model_based}
\input{sections/04_methods_learning}
\input{sections/06_empirical_results}
\input{sections/07_planned_evaluation}

\bibliographystyle{plainnat}
\bibliography{references}

\end{document}

%% file: macros.tex
\newcommand{\uff}{\mathbf{u}_{\mathrm{ff}}}
\newcommand{\vx}{\mathbf{x}}
\newcommand{\vq}{\mathbf{q}}
\newcommand{\Mmat}{\mathbf{M}}
\newcommand{\Jmat}{\mathbf{J}}

%% file: sections/00_abstract.tex
This paper presents the design, development, and control of an open-source bipedal robot for research.
Built with low-cost fabrication and 3D-printed components, our robot has more compliant legs than comparable robots.
We hypothesize that a single linear hip-spring model captures this compliance across three walking controllers, though model-based and learned approaches differ sharply in their sensitivity to model mismatch.
As a baseline, a capture point controller corrects for leg deflection with a static deformation compensator.
Two reinforcement learning (RL) policies, learned with Proximal Policy Optimization (PPO) and the Analytic Policy Gradient (APG), use domain randomization over the spring stiffness.
In held-out simulations, RL policies learned on the compliant model walk over a wider range of stiffness and withstand stronger pushes than the capture point controller, whose compensator requires stiffness-specific tuning, while trading off delay tolerance relative to rigid-model policies under fixed-latency learning.
On hardware, compensating with the spring model reduces kinematic stance-foot position error, and the capture point controller walks more steadily with compensation than without.
Matched hardware tests across all three controllers are planned for the full paper.

%% file: sections/01_introduction.tex
\section{Introduction}\label{sec:hypotheses}

Commercially available humanoid robots have become capable platforms for research, but many remain closed-source and are difficult to modify or repair.
Recent open-source designs have addressed this by building robots using 3D printing, CNC, and off-the-shelf components~\cite{grimminger2020open, chi2025berkeleylite, shi2025toddlerbot, ficht2025agiloped}.
However, printed structures often deflect under load, and how this compliance affects bipedal walking is not well studied.

\begin{figure}[t!]
    \centering
    \includegraphics{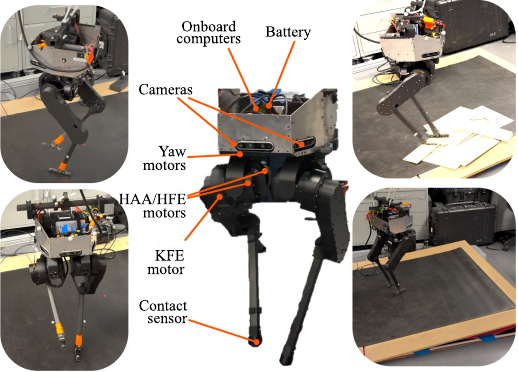}
    \caption{Our bipedal robot with its main components, shown in preliminary capture point tests on flat ground (left), obstacles (top right), and a slope (bottom right). HAA, HFE: hip abduction/adduction and flexion/extension; KFE: knee flexion/extension.}
    \label{fig:robot_biped}
\end{figure}

\textbf{Contributions.} We introduce a low-cost, open-source bipedal robot (\Cref{fig:robot_biped}) built from 3D-printed parts, waterjet aluminum, and carbon fiber plates.
This lightweight construction makes its legs (particularly in hip roll) more compliant for its weight and height than comparable bipeds and humanoids (\Cref{tab:stiffness}).
We evaluate two control paradigms: (1) a baseline capture point controller with deformation compensation, and (2) RL policies learned in simulation with domain randomization over the compliance model, using model-free PPO and model-based APG.
Hardware and control code will be released as open source upon acceptance.

\textbf{Hypothesis.} Inspired by hip-flexibility modeling on a full-size humanoid~\cite{10000135}, we hypothesize that (i) the combined intrinsic compliance of our 3D-printed robot can be captured by a single linear hip-spring model for walking (\Cref{sec:deformation}).
We further hypothesize that (ii) the two control paradigms respond differently to stiffness mismatch: static compensation in capture point control requires gains tuned to leg stiffness, whereas modeling hip compliance in simulation (\Cref{sec:deformation_RL}) widens the stiffness robustness of learned policies, potentially trading off delay tolerance.
Comparing all three controllers under out-of-distribution perturbations tests this trade-off and whether domain randomization alone absorbs the compliance.

%% file: sections/02_related_work.tex
\section{Related Work}

Mid-sized and child-sized bipedal robots include the MIT Humanoid~\cite{mit_biped}, HECTOR~\cite{li2024continuousdynamicbipedaljumping}, BRUCE~\cite{bruce}, Adam~\cite{ghansah2024dynamicwalkinghighlyunderactuated}, Leonardo~\cite{leo}, and the Berkeley Humanoid~\cite{2407.21781}.
More recent open-source designs print the structure itself~\cite{grimminger2020open, chi2025berkeleylite, shi2025toddlerbot, ficht2025agiloped}. These works either do not discuss structural deflection or report that it does not limit performance at their scale, whereas PANDORA~\cite{herron2024pandora} is designed to be structurally elastic.
Intentional compliance, such as the leaf springs of Cassie, is explicitly modeled as springs~\cite{Reher2019DynamicWW}.
For unintended structural flexibility, \citet{10000135} represent the hip links of the full-size humanoid TALOS as passive spring--damper joints, estimate their deflection from the hip torque, and include it in the posture estimate of a torque-controlled walking controller~\cite{romualdi2022flexibility}.
Our compensator uses a similar linear spring model on a position-controlled, 3D-printed robot. We test whether one such model, identified once, suffices for both a model-based controller and learned policies.

%% file: sections/05_hardware_design.tex
\section{Hardware Design}

Our robot weighs 7.4 kg, stands 80 cm tall (\Cref{fig:robot_biped}), and has a torso and two legs with 23 cm thighs, 30 cm shins, and elongated feet, each having 4 motors (hip yaw, HAA, HFE, and KFE). The KFE motor sits at the hip, driving the knee via a $1.5{:}1$ belt for low leg inertia. HAA, HFE, and KFE use MJBots QDD100 actuators rated at $16$\,Nm peak, mounted on 3D-printed Markforged Onyx hip brackets, and hip yaw uses belt-driven brushless motors rated at $4.4$\,Nm. Each carbon fiber shin joins the unactuated foot via a passive spring-loaded ankle hinge (treated as point contact) with an impact contact switch. The waterjet-aluminum torso with 3D-printed corners houses the yaw motors, up to 3 stereo cameras, a Jetson Orin, a Raspberry Pi (driving motors over CAN FD), an inertial measurement unit (IMU), power electronics, and a battery.

\begin{figure}[t]
    \centering
    \includegraphics[trim=0 6pt 0 0, clip]{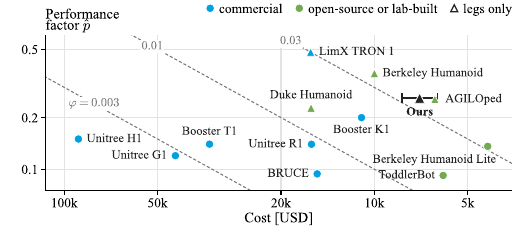}
    \caption{Performance factor $\hat{p}$ versus cost for research bipeds and humanoids released since 2020. Dashed lines mark constant $\varphi$. Research-version prices (as of November 2026) or published BOM are used, and $\hat{p}$ is from~\cite{chi2025berkeleylite} or published joint torque limits.}
    \label{fig:cost_performance}
\end{figure}

Low-cost fabrication and 3D-printed parts keep the robot lightweight but introduce structural compliance. Using the performance factor $\hat{p} = \sum_{i=1}^{N} |\tau_i^{\max}| / (N m g h)$~\cite{chi2025berkeleylite} (average peak torque across $N$ joints over mass $m$, gravity $g$, and height $h$), our robot achieves $\hat{p} = 0.26$ with a bill of materials (BOM) of about \$6k as purchased (\$8k at 2026 prices). This yields a performance-per-cost ratio $\varphi = \hat{p}/\mathrm{cost}$ of $0.03$--$0.04$/k\$, placing our robot near the frontier in~\Cref{fig:cost_performance}, matching AGILOped, exceeding similarly priced full humanoids (Berkeley Humanoid Lite, ToddlerBot), and costing a fraction of commercial bipeds. The normalized hip stiffness, defined as $\hat{k} = k/(m g h)$ following the torque normalization of~\cite{chi2025berkeleylite, shi2025toddlerbot}, is roughly $0.75\times$ that of TALOS~\cite{10000135} and several times lower than Cassie's leaf springs (\Cref{tab:stiffness}), making our robot more compliant than these peers.

\begin{table}[t]
    \centering
    \caption{Comparison of normalized leg stiffness.}
    \label{tab:stiffness}
    \setlength{\tabcolsep}{4.5pt}
    \begin{tabular}{@{}lrcc@{}}
    \hline
    Robot & Mass [kg] & Height [m] & Norm.\ stiffness $\hat{k}$ \\
    \hline
    Ours & 7.4 & 0.80 & 1.0, 2.3 \\
    TALOS~\cite{10000135, stasse2017talos} & 95.0 & 1.75 & 1.3, 3.0 \\
    Berkeley Humanoid Lite~\cite{chi2025berkeleylite} & 16.0 & 0.80 & 2.5 \\
    Cassie~\cite{reher2021inverse, Reher2019DynamicWW} & 33.3 & 1.00 & 6.1, 7.0 \\
    \hline
    \end{tabular}

    \vspace{2pt}
    \parbox{\linewidth}{\footnotesize Derived from absolute stiffness $k$ [Nm/rad] of each compliant leg element: 56 and 133 (ours, printed hip structure at HAA and HFE, \Cref{sec:deformation}); 2180 and 4900 (TALOS, left and right hip links, identified~\cite{10000135}); 319 (Berkeley Humanoid Lite, actuator gearbox, measured~\cite{chi2025berkeleylite}); 2000 and 2300 (Cassie, leaf springs~\cite{reher2021inverse}).}
\end{table}

%% file: sections/03_methods_model_based.tex
\section{Capture Point Control and Planning}\label{sec:model_based_control_and_planning}
\begin{figure*}[t]
    \centering
    \includegraphics[width=\linewidth]{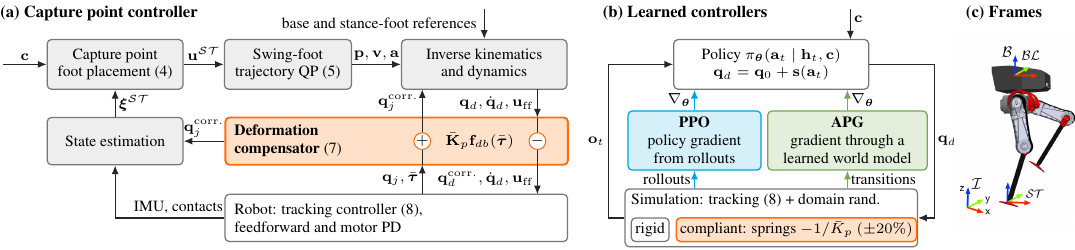}
    \caption{(a) Capture point control pipeline and (b) RL policy learning architecture (orange highlights where the spring model $\mathbf{\bar{K}}_p$ enters). (c) Coordinate frames: body-level frame $\mathcal{BL}$ (body frame $\mathcal{B}$ with vertical $z$-axis), stance-foot frame $\mathcal{ST}$ ($\mathcal{BL}$ shifted to the stance foot), and inertial frame $\mathcal{I}$.}
    \label{fig:controls_arch}
\end{figure*}

The capture point controller plans on a rigid-body model. From the estimated state, it selects the next foot placement, generates a swing-foot trajectory, and computes joint commands that the deformation compensator corrects before sending them to the motors (\Cref{fig:controls_arch}a).

\subsection{Capture Point Foot Placement}\label{sec:foot_placement_nonlinear_tracking_control}

Foot placement uses the capture point method based on the linear inverted pendulum (LIP) model, a point mass with massless limbs at constant center of mass (CoM) height $z_c$ above the stance foot. Letting $\mathbf{x}^\mathcal{ST}_c = [x_c, y_c]^\top$ denote the planar CoM position in $\mathcal{ST}$ (\Cref{fig:controls_arch}c), its dynamics are
\begin{equation} \label{eq:eqlipmodel}
\ddot{\mathbf{x}}^\mathcal{ST}_c(t)=\omega^{2}\mathbf{x}_c^\mathcal{ST}(t),
\end{equation}
where $\omega = \sqrt{g/z_c}$ is the natural frequency and $g$ the gravitational acceleration.
In the LIP model, the capture point, where stepping brings the robot to rest~\cite{Pratt2006}, is given by the divergent component of motion (DCM) $\boldsymbol{\xi}^\mathcal{ST} = [\xi_x, \xi_y]^\top$:
\begin{equation}
\label{eq:dcm}
\boldsymbol{\xi}^\mathcal{ST}=\vx^\mathcal{ST}_c+ \frac{1}{\omega} \dot{\vx}^\mathcal{ST}_c.
\end{equation}
With~\eqref{eq:dcm}, the dynamics~\eqref{eq:eqlipmodel} reduce to $\dot{\boldsymbol{\xi}}^\mathcal{ST}= \omega \boldsymbol{\xi}^\mathcal{ST}$.
A step lasts from one touchdown to the next, and two steps form a stride. Integrating over the nominal step time $T_s$ and expressing the DCM in the next stance-foot frame, placed at $\mathbf{u}_m^\mathcal{ST}$, gives
\begin{equation}\label{eq:delayed_eq}
\begin{aligned}
\boldsymbol{\xi}^\mathcal{ST}_{m+1} & = e^{\omega T_{s}} \boldsymbol{\xi}^\mathcal{ST}_{m} -  \mathbf{u}_{m}^\mathcal{ST},
\end{aligned}
\end{equation}
where $m$ is the step index. The swing foot is placed so that the end-of-step DCM equals a desired DCM, giving
\begin{equation}\label{eq:foot_planning}
    \mathbf{u}_m^\mathcal{ST} = -\boldsymbol{\xi}^\mathcal{ST}_{\mathrm{d}, m+1} + \boldsymbol{\xi}^\mathcal{ST}_m e^{\omega T_s}.
\end{equation}

The velocity command $\mathbf{c} = (\mathbf{v}_d, \dot{\psi}_d)$, the commanded planar velocity and yaw rate of the base, sets the desired DCM $\boldsymbol{\xi}^\mathcal{ST}_{\mathrm{d}} = \mathbf{v}_d/\omega$, plus a lateral offset of $\pm 3.6$\,cm whose sign alternates with the stance foot. The current capture point controller does not command yaw rate $\dot{\psi}_d$.
We re-evaluate~\eqref{eq:foot_planning} at every control cycle with the current DCM propagated over the remaining step time, $\boldsymbol{\xi}^\mathcal{ST}(t)\,e^{\omega (T_s - t)}$, enabling adaptive foot placement.
Here $t$ denotes the elapsed time since the beginning of the current step.
In steady state,~\eqref{eq:delayed_eq} and~\eqref{eq:foot_planning} give a mean walking velocity of $\mathbf{v}_d\,(e^{\omega T_s}-1)/(\omega T_s)$, about $1.76\,\mathbf{v}_d$ for $T_s = 0.25$\,s and $z_c = 0.57$\,m. We divide the commanded velocity by this factor in the simulations of~\Cref{tab:sim_transfer}.

\subsection{Swing-Foot Trajectory}\label{sec:interstep_foot_trajectory}

The swing-foot trajectory is obtained by solving the following quadratic program (QP):
\begin{equation}\label{eq:opt_feet}
\begin{array}{ll}
\underset{\mathbf{p}, \mathbf{v}, \mathbf{a}}{\operatorname{min}} & \sum\limits_{n=0}^{N-1}
w_a \|\mathbf{a}_n\|^2 \!+\! \|\mathbf{p}_N \!-\! \mathbf{p}^{\mathrm{d}}\|_{\mathbf{W}_p}^2 \!+\! \|\mathbf{v}_N \!-\! \mathbf{v}^{\mathrm{d}}\|_{\mathbf{W}_v}^2 \\
\text {s.t.}
& \mathbf{p}_{n+1} = \mathbf{p}_n  +\mathbf{v}_n \mathrm{\Delta t}; \; \mathbf{v}_{n+1} = \mathbf{v}_n + \mathbf{a}_n \mathrm{\Delta t} \\
& \mathbf{p}_0 = \mathbf{p}_0^\mathrm{d}; \; \mathbf{v}_0 = \mathbf{v}_0^\mathrm{d}; \; \mathbf{p}_n \in \mathcal{P}; \; \mathbf{v}_n \in \mathcal{V}; \; \mathbf{a}_n \in \mathcal{A} \\
& p_{n_k:n_{k'}}^z = p_{\mathrm{height}} \quad \text{ (trapezoidal profile)},
\end{array}
\end{equation}
where $\mathbf{p}$, $\mathbf{v}$, and $\mathbf{a}$ are the swing-foot position, velocity, and acceleration in $\mathcal{ST}$, $w_a > 0$ and diagonal $\mathbf{W}_p, \mathbf{W}_v \succ 0$ are cost weights, and $N$ periods $\Delta t$ span the remaining step time ($N \Delta t = T_s - t$). Here $\mathbf{p}_0^\mathrm{d}$ and $\mathbf{v}_0^\mathrm{d}$ are initial states, $\mathbf{p}^{\mathrm{d}}$ is the desired foot placement~\eqref{eq:foot_planning}, $\mathbf{v}^{\mathrm{d}}$ is the touchdown velocity, and $\mathcal{P}, \mathcal{V}, \mathcal{A}$ are feasible sets. The last constraint holds height $p_{\mathrm{height}}$ over steps $n_k$ to $n_{k'}$.

\subsection{Inverse Kinematics and Dynamics}\label{sec:ik}

Inverse kinematics uses damped least squares (Levenberg-Marquardt), applied concurrently to the base, the swing foot, and the stance foot. The desired joint velocities $\dot{\vq}_d$ and accelerations $\ddot{\vq}_d$ follow from the concatenated Jacobians of these bodies.
In contact, the robot follows the Lagrangian multi-body dynamics with the contact constraints~\eqref{eq:el1}~\cite{reher2020dynamic, 5509646}, assuming that the contact point $\mathbf{x}_{C}$ does not slip during stance.
\begin{equation}\label{eq:el1}
\begin{aligned}
& \Mmat(\vq) \ddot{\vq}+\mathbf{C}(\vq, \dot{\vq})\dot{\vq} + \mathbf{G}(\vq) =  \mathbf{B} \mathbf{u}+ \Jmat_{C}^\top \boldsymbol{\lambda}, \\
& \mathbf{\dot{x}}_{C} = \Jmat_{C} \dot{\vq} = \mathbf{0}, \\
& \mathbf{\ddot{x}}_{C} = \Jmat_{C} \ddot{\vq} + \dot{\Jmat}_{C} \dot{\vq} = \mathbf{0}.
\end{aligned}
\end{equation}
Here $\vq = (\mathbf{x}_b, \boldsymbol{R}_b, \vq_j)$ are the generalized coordinates (base position $\mathbf{x}_b$, orientation $\boldsymbol{R}_b$, and joint angles $\vq_j$), $\Mmat$ is the inertia matrix, $\mathbf{C}$ is the Coriolis and centrifugal matrix, $\mathbf{G}$ is the generalized gravitational force vector, $\mathbf{B}$ is the actuation matrix, $\mathbf{u} \in \mathbb{R}^{n}$ are the motor torques, $\Jmat_{C}$ is the Jacobian of the $k$ contact constraints, and $\boldsymbol{\lambda} \in \mathbb{R}^{k}$ is the contact wrench.
Because the contact wrench $\boldsymbol{\lambda}$ is unknown, we use projected inverse dynamics~\cite{aghili_unified_2005}. With $\mathbf{P} = \mathbf{I} - \Jmat_C^+ \Jmat_C$ projecting onto the constraint null space,~\eqref{eq:el1} gives $\mathbf{P}(\Mmat\ddot{\vq}+\mathbf{C}\dot{\vq}+\mathbf{G}) = \mathbf{P}\mathbf{B}\mathbf{u}$ and the feedforward torque $\uff = [\mathbf{P}\mathbf{B}]^+ \mathbf{P} \left(\Mmat \ddot{\vq}_d + \mathbf{C} \dot{\vq} + \mathbf{G}\right)$, where $\ddot{\vq}_d$ concatenates the desired base and joint accelerations.

\subsection{Deformation Compensator}\label{sec:deformation}

Because leg deformation displaces the foot from the placement~\eqref{eq:foot_planning}, we offset the joint angles by the estimated deflection
\begin{equation}\label{eq:deformation}
\vq_j^{\mathrm{corr.}} = \vq_j + \mathbf{\bar{K}}_p \mathbf{f}_{db}(\bar{\boldsymbol{\tau}}), \quad  \vq_{d}^{\mathrm{corr.}} = \vq_{d} - \mathbf{\bar{K}}_p \mathbf{f}_{db}(\bar{\boldsymbol{\tau}}),
\end{equation}
where $\vq_j$ are encoder angles, $\vq_d$ are desired angles from inverse kinematics (\Cref{sec:ik}), and $\bar{\boldsymbol{\tau}}$ are measured motor torques. The deadband $\mathbf{f}_{db}$ rejects low-torque noise ($f_{db}(\tau)=\tau$ if $|\tau|\geq\tau_0$, else zero), and $\mathbf{\bar{K}}_p$ holds the negative diagonal joint compliances [rad/Nm] of a linear spring model (under load the link lags the encoder, so $\mathbf{\bar{K}}_p\,\mathbf{f}_{db}(\bar{\boldsymbol{\tau}})$ estimates deflection).
The first correction accounts for leg deflection in the rigid-body model; the second moves the foot toward its planned placement.
$\mathbf{\bar{K}}_p$ is diagonal and identical for both legs: $-0.018$\,rad/Nm for HAA, $-0.0075$\,rad/Nm for HFE, and zero for KFE and hip yaw, with $\tau_0 = 1$\,Nm.
We tune $\mathbf{\bar{K}}_p$ in a static test with the leg under load, adjusting each gain until the foot position computed from the corrected angles~\eqref{eq:deformation} matches the one measured by motion capture.

\subsection{Tracking Controller and State Estimation}\label{sec:state_estimation}
The tracking controller adds feedback to $\uff$ as
\begin{equation}\label{eq:main_controller_biped}
\mathbf{u} = \uff  - \mathbf{K}_d(\dot{\vq}_j - \dot{\vq}_{d}) - \mathbf{K}_p (\vq_j - \vq_{d}^{\mathrm{corr.}}),
\end{equation}
with positive proportional-derivative (PD) gains $\mathbf{K}_p$, $\mathbf{K}_d$ for all $n = 8$ joints (hip yaw, HAA, HFE, and KFE of each leg).
The feedforward torque uses the corrected angles~\eqref{eq:deformation}, whereas PD feedback runs in the motor drivers on encoder angles.
Substituting~\eqref{eq:deformation} into~\eqref{eq:main_controller_biped} adds positive torque feedback $-\mathbf{K}_p\mathbf{\bar{K}}_p\mathbf{f}_{db}(\bar{\boldsymbol{\tau}})$ ($\bar{K}_p < 0$), whose loop gain $\mathbf{K}_p|\mathbf{\bar{K}}_p|$ ($0.69$ at HAA for $K_p = 38.1$\,Nm/rad) can destabilize stiffer joints.

An error-state Kalman filter (ESKF)~\cite{sola2017quaternionkinematicserrorstatekalman} estimates the base velocity, orientation, and angular velocity from the IMU and joint encoders, taking the velocity of the foot in contact as zero.

%% file: sections/04_methods_learning.tex
\section{Reinforcement Learning-Based Control}\label{sec:RL_controller}

\subsection{Formulation and Learners}\label{sec:prob_formulation_RL}

We formulate the locomotion problem as a Markov Decision Process.
The policy $\pi_{\boldsymbol{\theta}}(\mathbf{a}_t \mid \mathbf{h}_t, \mathbf{c})$, parameterized by $\boldsymbol{\theta}$, maps the velocity command $\mathbf{c}$ of~\Cref{sec:foot_placement_nonlinear_tracking_control} and a history $\mathbf{h}_t:=(\mathbf{o}_{t-h}, \mathbf{a}_{t-h}, \ldots, \mathbf{o}_t)$ of past observations and actions over a horizon $h$ to the next action $\mathbf{a}_t$, once per control cycle.

Like the capture point controller, the policy drives the motors through~\eqref{eq:main_controller_biped}, but without compensation ($\vq_d^{\mathrm{corr.}} = \vq_d$) and with desired joint angles only. Specifically, $\vq_d = \vq_0 + \mathbf{s}(\mathbf{a}_t)$ with $\dot{\vq}_d = \mathbf{0}$ and $\uff = \mathbf{0}$, where $\vq_0$ is a bent-knee standing pose and $\mathbf{s}$ scales $\mathbf{a}_t \in [-1, 1]^n$ to each joint's range.
We model control-loop latency as a one-step delay between policy output and execution.

The observation $\mathbf{o}_t$ (\Cref{fig:controls_arch}b) includes three base signals in the body frame $\mathcal{B}$: linear velocity from the state estimator (\Cref{sec:state_estimation}), angular velocity from the IMU, and the upward direction from $\boldsymbol{R}_b$. It also includes the encoder joint offsets $\vq_j - \vq_0$ and velocities $\dot{\vq}_j$, the previous action $\mathbf{a}_{t-1}$, and a gait-phase signal. We add sensor noise during learning, and $\mathbf{h}_t$ holds three frames ($h = 2$).
The critic also receives privileged information: noise-free measurements, contacts, torques, spring deflections, and the randomized parameters.

The reward (summed over an episode for the return in~\Cref{fig:rl_learning}) encourages tracking of the velocity command $\mathbf{c}$, foot air time, and sinusoidal gait-aligned foot trajectories. It also penalizes motor torques, action rates, foot slip, and joint deviations from nominal angles.

We learn policies using two algorithms: model-free PPO~\cite{ppo} with an asymmetric critic, and model-based APG through a learned world model, following SuperMimic~\cite{liao2026supermimic}.
We fit a deterministic world model with reward and termination heads to privileged-state transitions and update the policy by backpropagating the return over $H = 32$ steps in the frozen model. The simulator need not be differentiable.

\subsection{Compliance Model and Domain Randomization}\label{sec:deformation_RL}

We model structural deformation with two passive spring joints per leg (roll and pitch) in series with the hip actuators between hip yaw and HAA. Their stiffness $k = -1/\bar{K}_p$ comes from the capture point gains (\Cref{sec:deformation}, \Cref{tab:stiffness}), with critical damping $2\sqrt{I k}$ using the standing leg inertia $I$ about each spring axis. The policy does not observe the springs. We learn policies on this compliant model or the rigid model.

For sim-to-real transfer, each episode randomizes floor friction, link and torso masses, initial joint angles, PD gains $\mathbf{K}_p$ and $\mathbf{K}_d$, and velocity commands within $\pm 0.3$\,m/s per axis. We also apply base pushes up to $1$\,m/s and, on the compliant model, vary spring stiffness and damping by $\pm 20\%$.

%% file: sections/06_empirical_results.tex
\section{Results}

\begin{figure}[t]
    \centering
    \includegraphics{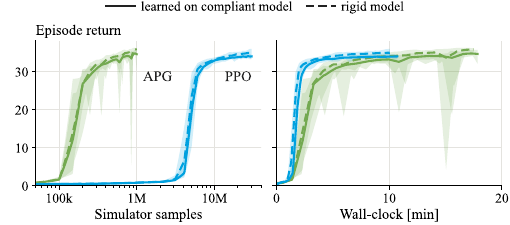}
    \caption{Learning curves of APG and PPO on the compliant and rigid models, showing episode return versus simulator samples (left) and wall-clock time (right). Lines and shaded bands denote the mean and min--max range over 20 seeds run sequentially.}
    \label{fig:rl_learning}
\end{figure}

\begin{table*}[t]
    \centering
    \caption{Controller performance and robustness in simulation on the held-out test model.}
    \label{tab:sim_transfer}
    \setlength{\tabcolsep}{4pt}
    \begin{tabular}{l@{\hspace{10pt}}cc@{\hspace{12pt}}c@{\hspace{0pt}}*{4}{w{c}{2.3em}}@{\hspace{10pt}}c@{\hspace{0pt}}*{2}{w{c}{2.5em}}@{\hspace{10pt}}c@{\hspace{0pt}}*{2}{w{c}{2.9em}}}
    \hline
     & \multicolumn{2}{c}{Nominal stiffness} & & \multicolumn{10}{c}{Out of training distribution: success rate [\%]} \\
    \cline{2-3}\cline{5-14}
     & Success & Velocity & & \multicolumn{4}{c}{Hip stiffness ($\times$ nominal)} & & \multicolumn{2}{c}{Push [m/s]} & & \multicolumn{2}{c}{Added delay [ms]} \\
    \cline{5-8}\cline{10-11}\cline{13-14}
    Controller & rate [\%] & error [m/s] & & 0.35 & 0.5 & 4 & rigid & & 1.5 & 2 & & 15 & 20 \\
    \hline
    Capture point, w/o compensator & 100 & 0.156 & & \cellcolor[gray]{0.85}42 & \cellcolor[gray]{0.95}78 & 100 & 100 & & \cellcolor[gray]{0.76}3 & \cellcolor[gray]{0.75}0 & & \cellcolor[gray]{0.97}87 & \cellcolor[gray]{0.90}60 \\
    Capture point, nominal $\mathbf{\bar{K}}_p$ & 95 & 0.184 & & \cellcolor[gray]{0.96}84 & \cellcolor[gray]{0.86}44 & \cellcolor[gray]{0.96}84 & \cellcolor[gray]{0.75}0 & & \cellcolor[gray]{0.75}1 & \cellcolor[gray]{0.75}0 & & \cellcolor[gray]{0.91}66 & \cellcolor[gray]{0.95}78 \\
    Capture point, $0.75\,\mathbf{\bar{K}}_p$ & 99 & 0.149 & & \cellcolor[gray]{0.94}75 & \cellcolor[gray]{0.88}51 & 100 & \cellcolor[gray]{0.99}96 & & \cellcolor[gray]{0.75}2 & \cellcolor[gray]{0.75}0 & & \cellcolor[gray]{0.90}61 & \cellcolor[gray]{0.94}78 \\
    PPO-rigid & 100 & 0.115 & & \cellcolor[gray]{0.79}17 & \cellcolor[gray]{0.95}79 & 100 & 100 & & \cellcolor[gray]{0.92}69 & \cellcolor[gray]{0.83}33 & & \cellcolor[gray]{0.91}66 & \cellcolor[gray]{0.78}12 \\
    PPO-compliant & 100 & 0.118 & & \cellcolor[gray]{0.96}85 & 100 & 100 & 100 & & \cellcolor[gray]{0.96}86 & \cellcolor[gray]{0.87}48 & & \cellcolor[gray]{0.87}49 & \cellcolor[gray]{0.76}3 \\
    APG-rigid & 100 & 0.151 & & \cellcolor[gray]{0.75}1 & \cellcolor[gray]{0.89}57 & 100 & 100 & & \cellcolor[gray]{0.99}95 & \cellcolor[gray]{0.91}66 & & \cellcolor[gray]{1.00}99 & \cellcolor[gray]{0.98}91 \\
    APG-compliant & 100 & 0.155 & & \cellcolor[gray]{0.87}46 & \cellcolor[gray]{0.99}96 & 100 & 100 & & \cellcolor[gray]{0.99}94 & \cellcolor[gray]{0.91}65 & & \cellcolor[gray]{0.94}77 & \cellcolor[gray]{0.84}36 \\
    \hline
    \end{tabular}

    \vspace{2pt}
    \parbox{\linewidth}{\footnotesize Darker shading indicates lower success rate ($200$ episodes per seed, $20$ seeds per policy). Velocity error is body-frame 2D root-mean-square (RMS), added delay is beyond each controller's nominal loop ($10$\,ms for RL), and most failed capture point runs under stiffness or delay fall during the $2.5$\,s startup.}
\end{table*}

\begin{figure}[t]
    \centering
    \includegraphics{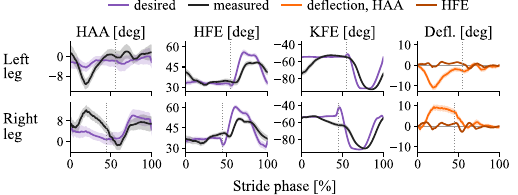}\\[3pt]
    \includegraphics{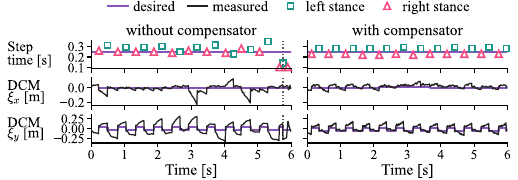}
    \caption{Capture point controller on hardware. Top: with deformation compensator; desired and measured (compensated) HAA, HFE, and KFE angles and estimated deflection~\eqref{eq:deformation} at HAA and HFE over the stride (mean $\pm$ standard deviation over 136 strides; dotted: end of stance). Bottom: comparison of $6$\,s runs without (left; dotted: controller stop) and with compensation (right); step time by stance foot against $T_s$ and measured vs.\ desired DCM at step start.}
    \label{fig:knee_hip_joint_performance}
\end{figure}

\begin{figure}[t]
    \centering
    \includegraphics{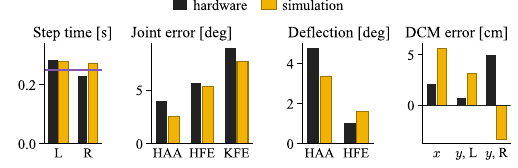}
    \caption{Comparison of the hardware experiment and its simulated replay for the capture point controller with deformation compensation, reported as means over steps or strides: step time by stance foot (L, R; violet: $T_s$), RMS joint error, RMS estimated deflection, and DCM error at step start.}
    \label{fig:sim_to_real}
\end{figure}

\subsection{Experimental Setup}

We simulate the robot in MuJoCo~\cite{todorov2012mujoco} from a model exported from its computer-aided design, with motors modeled so that the same control gains apply in simulation and on hardware, and using simulated body-frame velocity. All controllers run at $100$\,Hz with $K_p = 38.1$\,Nm/rad and $K_d = 3.18, 0.95, 0.5$\,Nms/rad for HAA/HFE, KFE, and hip yaw, with a fixed $10$\,ms one-step delay for RL.
We solve the swing-foot QP from~\eqref{eq:opt_feet} using OSQP~\cite{osqp}, compute inverse kinematics and dynamics using Pinocchio~\cite{carpentier2019pinocchio}, and run the controller on the onboard Jetson Orin.

We learn the RL policies on a walking task derived from the MuJoCo Playground joystick environments~\cite{mujoco_playground_2025}, running CPU MuJoCo rollouts and PyTorch MPS updates on an Apple M4 Pro. Domain randomization varies friction over $0.4$--$1.0$, link masses and PD gains by $\pm 10\%$, torso mass by $\pm 0.5$\,kg, and yaw commands within $\pm 0.3$\,rad/s, without delay randomization. PPO trains with 4096 parallel environments for $3\times10^{7}$ samples and APG with 256 for $10^{6}$.
APG reaches a mean return of 30 after $3\times10^{5}$ samples and PPO after $7\times10^{6}$, but PPO is faster in wall-clock time in our setup (\Cref{fig:rl_learning}).

\subsection{Simulation Experiments with the Three Controllers}

We evaluate all controllers on identical episodes (\Cref{tab:sim_transfer}) using a held-out test model not used for policy learning or the robot's gains. Relative to~\Cref{sec:deformation_RL}, this model moves the passive hip springs to the 3D-printed hip bracket plate and adds a $300$\,Nm/rad torsional spring at each KFE joint for knee-belt compliance. Each 10\,s episode starts with $2.5$\,s of stepping in place, then random commands $\mathbf{c}$ within $\pm 0.2$\,m/s and $\pm 0.2$\,rad/s, ending in a fall if the base tips past horizontal or drops below $0.3$\,m. Over 200 episodes per seed (20 seeds per policy), we report fall-free success rate and body-frame 2D root-mean-square (RMS) velocity error, varying one out-of-distribution parameter beyond~\Cref{sec:deformation_RL}: hip stiffness, base velocity-impulse pushes, or added delay.

Three trends emerge from~\Cref{tab:sim_transfer}. First, every controller reaches at least $95\%$ success rate at nominal stiffness. Second, static compensation is sensitive to stiffness mismatch. Nominal $\mathbf{\bar{K}}_p$ raises the success rate at $0.35\times$ from $42\%$ to $84\%$, lowers it at $0.5\times$ from $78\%$ to $44\%$ during startup, and destabilizes stiffer legs via positive torque feedback (\Cref{sec:state_estimation}) to $84\%$ at $4\times$ and $0\%$ when rigid. Scaling $\mathbf{\bar{K}}_p$ by $0.75$, chosen on separate episodes, recovers stiffer legs at $96$--$100\%$ but leaves $0.5\times$ at $51\%$. Per-stiffness gains from $0$ to $1.5\times$ never improve on these rows, and $1.5\,\mathbf{\bar{K}}_p$ at nominal stiffness drops the success rate to $51\%$ as $K_p|\bar{K}_p| \to 1$. Third, learning on the compliant model widens stiffness and PPO push margins, while lowering delay tolerance under fixed-latency learning. Both compliant-model policies hold $\ge 96\%$ from $0.5\times$ to rigid, beat rigid-model policies on soft hips with $85\%$ versus $17\%$ for PPO at $0.35\times$ and $96\%$ versus $57\%$ for APG at $0.5\times$, and survive $2$\,m/s pushes at up to $65\%$ versus $0\%$ for capture point. However, APG drops from $91\%$ to $36\%$ at $20$\,ms delay, while PPO's $66\%$ to $49\%$ drop at $15$\,ms lies within seed spread. APG handles pushes and delay better than PPO, but APG-compliant reaches only $46\%$ at $0.35\times$.

\subsection{Capture Point Controller on Hardware}

On hardware, we evaluated capture point walking on flat ground. \Cref{fig:knee_hip_joint_performance} shows a $70$\,s compensated trial ($272$ fall-free steps) nearly in place under small joystick commands. Joint motion repeats over strides, with RMS tracking errors of about $4^\circ$, $6^\circ$, and $9^\circ$ for HAA, HFE, and KFE. Estimated deflection reaches about $10^\circ$ at HAA and stays below $3^\circ$ at HFE (\Cref{fig:knee_hip_joint_performance}, top right), while compensated HAA remains $6^\circ$--$8^\circ$ from reference in stance. Step times differ across legs, and initial-step DCM averages within $5$\,cm of target (\Cref{fig:knee_hip_joint_performance}, bottom; \Cref{fig:sim_to_real}).
Without compensation, three runs produced eight stepping segments of $5$--$111$ steps, four ending in DCM divergence (\Cref{fig:knee_hip_joint_performance}, bottom left). Step-time standard deviation (SD) was $13$--$76$\,ms versus $6$\,ms with it. In simulation, the uncompensated controller completes every rigid-model episode (\Cref{tab:sim_transfer}).

Using the motion-capture base pose, a stance foot located via kinematics should stay stationary. Uncorrected encoders yield a $36$\,mm RMS stance-foot residual, reduced to $15$\,mm with compensation. Refitting gains on this trial yields $-0.018$ and $-0.006$\,rad/Nm, matching~\Cref{sec:deformation}. Uncorrected replay yields $17$\,mm, about half of hardware's $36$\,mm.

The simulated replay in~\Cref{fig:sim_to_real} matches HFE and KFE tracking errors but misses step-time asymmetry, shows half the peak estimated HAA deflection, and drifts $0.19$\,m/s sideways and $0.25$\,m/s forward. Since refitting recovers the static $\mathbf{\bar{K}}_p$, the $2\times$ larger hardware residual points to higher HAA torques, unmodeled knee-belt or ankle compliance, or leg asymmetry.

%% file: sections/07_planned_evaluation.tex
\section{Discussion}\label{sec:planned_evaluation}

\textbf{Summary of findings.} In simulation, static compensation is sensitive to stiffness mismatch, aiding only the softest hips and destabilizing stiffer legs via positive torque feedback. RL policies learned on the compliant model walk from $0.5\times$ to rigid and withstand stronger pushes, at the cost of delay tolerance under fixed-latency learning. On hardware, static compensation reduced stance-foot error and stabilized walking in our trials.

\textbf{Limitations and planned experiments.} Three gaps limit our hardware conclusions: hip-spring validation relies on one walking trial; simulated replay reproduces half of the uncorrected stance-foot error; and RL evaluations remain in simulation. The following experiments are motivated as follow-ups: \textbf{E1 (spring model)} will measure deflections under calibrated loads, ring-down damping, and slow squats with motion capture to identify per-leg hip stiffness and knee-belt, ankle, and drivetrain compliance. Comparing rigid, linear, and nonlinear fits will test if a linear model suffices. \textbf{E2 (capture point)} will run matched trials across speeds, obstacles, and slopes comparing no compensation against nominal, scaled, estimation-only, and feedforward-torque variants. Measuring survival, velocity tracking, step-time SD, and DCM error will test whether compensation improves stability. \textbf{E3 (learned control)} will learn the~\Cref{tab:sim_transfer} policies using the E1 model, delay randomization to test delay loss, and no ESKF velocity. Deploying them zero-shot on soft, stock, and stiffened brackets under pushes and delays will test whether compliance modeling beats rigid-model randomization and history.

%% file: main.bbl
\begin{thebibliography}{27}
\providecommand{\natexlab}[1]{#1}
\providecommand{\url}[1]{\texttt{#1}}
\expandafter\ifx\csname urlstyle\endcsname\relax
  \providecommand{\doi}[1]{doi: #1}\else
  \providecommand{\doi}{doi: \begingroup \urlstyle{rm}\Url}\fi

\bibitem[Aghili(2005)]{aghili_unified_2005}
Farhad Aghili.
\newblock \href{https://doi.org/10.1109/TRO.2005.851380}{A unified approach for
  inverse and direct dynamics of constrained multibody systems based on linear
  projection operator: Applications to control and simulation}.
\newblock \emph{IEEE Transactions on Robotics}, 21\penalty0 (5):\penalty0
  834--849, October 2005.

\bibitem[Carpentier et~al.(2019)]{carpentier2019pinocchio}
Justin Carpentier et~al.
\newblock \href{https://doi.org/10.1109/SII.2019.8700380}{The Pinocchio C++
  library -- A fast and flexible implementation of rigid body dynamics
  algorithms and their analytical derivatives}.
\newblock In \emph{IEEE International Symposium on System Integrations (SII)},
  2019.

\bibitem[Chi et~al.(2025)]{chi2025berkeleylite}
Yufeng Chi et~al.
\newblock \href{https://roboticsproceedings.org/rss21/p062.html}{Demonstrating
  Berkeley Humanoid Lite: An open-source, accessible, and customizable
  3D-printed humanoid robot}.
\newblock In \emph{Proceedings of Robotics: Science and Systems}, Los Angeles,
  CA, USA, June 2025.

\bibitem[Chignoli et~al.(2021)Chignoli, Kim, Stanger{-}Jones, and
  Kim]{mit_biped}
Matthew Chignoli, Donghyun Kim, Elijah Stanger{-}Jones, and Sangbae Kim.
\newblock \href{https://arxiv.org/abs/2104.09025}{The MIT humanoid robot:
  Design, motion planning, and control for acrobatic behaviors}.
\newblock \emph{CoRR}, abs/2104.09025, 2021.

\bibitem[Ficht et~al.(2025)Ficht, Denninger, and Behnke]{ficht2025agiloped}
Grzegorz Ficht, Luis Denninger, and Sven Behnke.
\newblock \href{https://arxiv.org/abs/2509.09364}{AGILOped: Agile open-source
  humanoid robot for research}.
\newblock arXiv preprint arXiv:2509.09364, 2025.

\bibitem[Ghansah et~al.(2024)Ghansah, Kim, Li, and
  Ames]{ghansah2024dynamicwalkinghighlyunderactuated}
Adrian~B. Ghansah, Jeeseop Kim, Kejun Li, and Aaron~D. Ames.
\newblock \href{https://arxiv.org/abs/2406.13115}{Dynamic walking on highly
  underactuated point foot humanoids: Closing the loop between HZD and HLIP}.
\newblock arXiv preprint arXiv:2406.13115, 2024.

\bibitem[Grimminger et~al.(2020)]{grimminger2020open}
Felix Grimminger et~al.
\newblock \href{https://doi.org/10.1109/LRA.2020.2976639}{An open
  torque-controlled modular robot architecture for legged locomotion
  research}.
\newblock \emph{IEEE Robotics and Automation Letters}, 5\penalty0 (2):\penalty0
  3650--3657, 2020.

\bibitem[Herron et~al.(2024)]{herron2024pandora}
Connor~W. Herron et~al.
\newblock \href{https://arxiv.org/abs/2407.18558}{PANDORA: The open-source,
  structurally elastic humanoid robot}.
\newblock \emph{arXiv preprint arXiv:2407.18558}, 2024.

\bibitem[Kim et~al.(2021)Kim, Spieler, Lupu, Ramezani, and Chung]{leo}
Kyunam Kim, Patrick Spieler, Elena-Sorina Lupu, Alireza Ramezani, and Soon-Jo
  Chung.
\newblock \href{https://doi.org/10.1126/scirobotics.abf8136}{A bipedal walking
  robot that can fly, slackline, and skateboard}.
\newblock \emph{Science Robotics}, 6\penalty0 (59):\penalty0 eabf8136, 2021.

\bibitem[Li et~al.(2024)Li, Kolt, and
  Nguyen]{li2024continuousdynamicbipedaljumping}
Junheng Li, Omar Kolt, and Quan Nguyen.
\newblock \href{https://arxiv.org/abs/2404.11807}{Continuous dynamic bipedal
  jumping via real-time variable-model optimization}.
\newblock arXiv preprint arXiv:2404.11807, 2024.

\bibitem[Liao et~al.(2024)Liao, Zhang, Huang, Huang, Li, and
  Sreenath]{2407.21781}
Qiayuan Liao, Bike Zhang, Xuanyu Huang, Xiaoyu Huang, Zhongyu Li, and Koushil
  Sreenath.
\newblock \href{https://arxiv.org/abs/2407.21781}{Berkeley Humanoid: A research
  platform for learning-based control}.
\newblock arXiv preprint arXiv:2407.21781, 2024.

\bibitem[Liao et~al.(2026)]{liao2026supermimic}
Qiayuan Liao et~al.
\newblock \href{https://arxiv.org/abs/2610.28480}{SuperMimic: Scaling humanoid
  whole-body control with one differentiable world model}.
\newblock \emph{Conference on Robot Learning (CoRL); arXiv:2610.28480}, 2026.

\bibitem[Liu et~al.(2022)Liu, Shen, Zhang, Zhang, Zhu, and Hong]{bruce}
Yeting Liu, Junjie Shen, Jingwen Zhang, Xiaoguang Zhang, Taoyuanmin Zhu, and
  Dennis Hong.
\newblock \href{https://doi.org/10.1109/ICRA46639.2022.9811790}{Design and
  control of a miniature bipedal robot with proprioceptive actuation for
  dynamic behaviors}.
\newblock In \emph{2022 International Conference on Robotics and Automation
  (ICRA)}, pages 8547--8553, 2022.

\bibitem[Mistry et~al.(2010)Mistry, Buchli, and Schaal]{5509646}
Michael Mistry, Jonas Buchli, and Stefan Schaal.
\newblock \href{https://doi.org/10.1109/ROBOT.2010.5509646}{Inverse dynamics
  control of floating base systems using orthogonal decomposition}.
\newblock In \emph{2010 IEEE International Conference on Robotics and
  Automation}, pages 3406--3412, 2010.

\bibitem[Pratt and Tedrake(2006)]{Pratt2006}
Jerry~E. Pratt and Russ Tedrake.
\newblock \href{https://doi.org/10.1007/978-3-540-36119-0_14}{Velocity-based
  stability margins for fast bipedal walking}.
\newblock In \emph{Fast Motions in Biomechanics and Robotics: Optimization and
  Feedback Control}, pages 299--324. Springer Berlin Heidelberg, Berlin,
  Heidelberg, 2006.

\bibitem[Reher and Ames(2020)]{reher2020dynamic}
Jenna Reher and Aaron~D. Ames.
\newblock \href{https://arxiv.org/abs/2010.07451}{Dynamic walking: Toward agile
  and efficient bipedal robots}.
\newblock arXiv preprint arXiv:2010.07451, 2020.

\bibitem[Reher and Ames(2021)]{reher2021inverse}
Jenna Reher and Aaron~D. Ames.
\newblock \href{https://doi.org/10.1109/ICRA48506.2021.9560906}{Inverse
  dynamics control of compliant hybrid zero dynamic walking}.
\newblock In \emph{2021 IEEE International Conference on Robotics and
  Automation (ICRA)}, pages 2040--2047, 2021.

\bibitem[Reher et~al.(2019)Reher, Ma, and Ames]{Reher2019DynamicWW}
Jenna Reher, Wen-Loong Ma, and Aaron~D. Ames.
\newblock \href{https://doi.org/10.23919/ECC.2019.8796090}{Dynamic walking with
  compliance on a Cassie bipedal robot}.
\newblock In \emph{2019 18th European Control Conference (ECC)}, pages
  2589--2595, 2019.

\bibitem[Romualdi et~al.(2022)Romualdi, Villa, Dafarra, Pucci, and
  Stasse]{romualdi2022flexibility}
Giulio Romualdi, Nahuel~A. Villa, Stefano Dafarra, Daniele Pucci, and Olivier
  Stasse.
\newblock
  \href{https://doi.org/10.1109/Humanoids53995.2022.10000157}{Whole-body
  control and estimation of humanoid robots with link flexibility}.
\newblock In \emph{2022 IEEE-RAS 21st International Conference on Humanoid
  Robots (Humanoids)}, pages 104--111, 2022.

\bibitem[Schulman et~al.(2017)Schulman, Wolski, Dhariwal, Radford, and
  Klimov]{ppo}
John Schulman, Filip Wolski, Prafulla Dhariwal, Alec Radford, and Oleg Klimov.
\newblock \href{https://arxiv.org/abs/1707.06347}{Proximal policy optimization
  algorithms}.
\newblock \emph{CoRR}, abs/1707.06347, 2017.

\bibitem[Shi et~al.(2025)Shi, Wang, Song, and Liu]{shi2025toddlerbot}
Haochen Shi, Weizhuo Wang, Shuran Song, and Karen Liu.
\newblock \href{https://proceedings.mlr.press/v305/shi25a.html}{ToddlerBot:
  Open-source ML-compatible humanoid platform for
  loco-manipulation}.
\newblock In \emph{Proceedings of the 9th Conference on Robot Learning}, volume
  305 of \emph{Proceedings of Machine Learning Research}, pages 4165--4189.
  PMLR, 2025.

\bibitem[Sol{\`a}(2017)]{sola2017quaternionkinematicserrorstatekalman}
Joan Sol{\`a}.
\newblock \href{https://arxiv.org/abs/1711.02508}{Quaternion kinematics for the
  error-state Kalman filter}.
\newblock arXiv preprint arXiv:1711.02508, 2017.

\bibitem[Stasse et~al.(2017)]{stasse2017talos}
Olivier Stasse et~al.
\newblock \href{https://doi.org/10.1109/HUMANOIDS.2017.8246947}{TALOS: A new
  humanoid research platform targeted for industrial applications}.
\newblock In \emph{2017 IEEE-RAS 17th International Conference on Humanoid
  Robotics (Humanoids)}, pages 689--695, 2017.

\bibitem[Stellato et~al.(2020)Stellato, Banjac, Goulart, Bemporad, and
  Boyd]{osqp}
Bartolomeo Stellato, Goran Banjac, Paul Goulart, Alberto Bemporad, and Stephen
  Boyd.
\newblock \href{https://doi.org/10.1007/s12532-020-00179-2}{OSQP: An operator
  splitting solver for quadratic programs}.
\newblock \emph{Mathematical Programming Computation}, 12\penalty0
  (4):\penalty0 637--672, February 2020.

\bibitem[Todorov et~al.(2012)Todorov, Erez, and Tassa]{todorov2012mujoco}
Emanuel Todorov, Tom Erez, and Yuval Tassa.
\newblock \href{https://doi.org/10.1109/IROS.2012.6386109}{MuJoCo: A physics
  engine for model-based control}.
\newblock In \emph{2012 IEEE/RSJ International Conference on Intelligent Robots
  and Systems}, pages 5026--5033. IEEE, 2012.

\bibitem[Villa et~al.(2022)]{10000135}
Nahuel~A. Villa et~al.
\newblock \href{https://doi.org/10.1109/Humanoids53995.2022.10000135}{Torque
  controlled locomotion of a biped robot with link flexibility}.
\newblock In \emph{2022 IEEE-RAS 21st International Conference on Humanoid
  Robots (Humanoids)}, pages 9--16, 2022.

\bibitem[Zakka et~al.(2025)]{mujoco_playground_2025}
Kevin Zakka et~al.
\newblock \href{https://arxiv.org/abs/2502.08844}{MuJoCo Playground}.
\newblock \emph{arXiv preprint arXiv:2502.08844}, 2025.

\end{thebibliography}
